\ifdefined\XeTeXversion\else\pdfoutput=1\fi
\documentclass[10pt,twocolumn]{article}

\usepackage[top=0.84in, bottom=0.84in, left=0.72in, right=0.72in, columnsep=0.26in, headheight=19pt]{geometry}
\usepackage[utf8]{inputenc}
\usepackage[T1]{fontenc}
\usepackage{mathpazo}
\usepackage[scaled=0.92]{helvet}
\usepackage{courier}
\usepackage{microtype}
\usepackage{amsmath,amssymb,amsfonts}
\usepackage{graphicx}
\usepackage{booktabs}
\usepackage{multirow}
\usepackage{array}
\usepackage{xcolor}
\usepackage{fancyhdr}
\usepackage{titlesec}
\usepackage{caption}
\usepackage{enumitem}
\usepackage{url}
\usepackage[numbers,sort&compress]{natbib}
\usepackage{hyperref}

\definecolor{citeblue}{HTML}{1D4ED8}
\definecolor{linkteal}{HTML}{0F766E}
\definecolor{rulegray}{HTML}{CBD5E1}
\definecolor{mutedtext}{HTML}{475569}

\hypersetup{
  colorlinks=true,
  linkcolor=citeblue,
  citecolor=citeblue,
  urlcolor=linkteal,
  pdftitle={Fast and Slow Thinking in AI},
  pdfauthor={GuangYang Wu}
}

\setcitestyle{authoryear,round,semicolon,aysep={,}}

\DeclareCaptionLabelSeparator{pipe}{\;\textbar\;}
\titleformat{\section}{\large\bfseries}{\thesection.}{0.55em}{}
\titleformat{\subsection}{\normalsize\bfseries}{\thesubsection.}{0.5em}{}
\titleformat{\subsubsection}{\small\bfseries\itshape}{\thesubsubsection.}{0.45em}{}
\titlespacing*{\section}{0pt}{11pt plus 3pt minus 2pt}{5pt plus 2pt}
\titlespacing*{\subsection}{0pt}{8pt plus 2pt minus 2pt}{3.5pt plus 1pt}
\titlespacing*{\subsubsection}{0pt}{6pt plus 2pt minus 1pt}{2pt}

\renewcommand{\headrulewidth}{0.4pt}
\renewcommand{\footrulewidth}{0.4pt}
\renewcommand{\headrule}{\hbox to\headwidth{\color{rulegray}\leaders\hrule height \headrulewidth\hfill}}
\renewcommand{\footrule}{\hbox to\headwidth{\color{rulegray}\leaders\hrule height \footrulewidth\hfill}}

\fancypagestyle{firstpage}{
  \fancyhf{}
  \renewcommand{\headrulewidth}{0pt}
  \renewcommand{\footrulewidth}{0.4pt}
  \fancyfoot[R]{\footnotesize\color{mutedtext}\thepage}
}

\setlist[itemize]{leftmargin=1.25em, itemsep=2.5pt, topsep=3.5pt, parsep=0pt}
\setlist[enumerate]{leftmargin=1.35em, itemsep=2.5pt, topsep=3.5pt, parsep=0pt}

\newcommand{\para}[1]{\vspace{3.5pt}\noindent\textbf{#1}\;}

\begin{document}
\thispagestyle{firstpage}

\twocolumn[{%
  \vspace{-10pt}
  \noindent{\small\sffamily\bfseries\color{linkteal}PREPRINT} \hfill {\small\color{mutedtext}December 2, 2026}\\[-4pt]
  {\color{rulegray}\rule{\textwidth}{0.6pt}}\\[10pt]
  {\LARGE\bfseries\raggedright Fast and Slow Thinking in AI\par}
  \vspace{8pt}
  {\normalsize\bfseries GuangYang Wu}\\[2pt]
  {\small\color{mutedtext}Independent Researcher}\\[4pt]
  {\footnotesize\color{mutedtext}Code \& Data:\;\url{https://github.com/JoeyMonki/Fast-and-Slow-Thinking-in-AI}}\\[8pt]
  {\color{rulegray}\rule{\textwidth}{0.6pt}}
  \vspace{12pt}
}]

\noindent{\small\bfseries
Human cognition balances fast, intuitive lookup (System~1) against slow, iterative deliberation (System~2). Translating fast and slow thinking into AI language models has inspired a wave of adaptive-compute Mixture-of-Experts (MoE) architectures that skip computation on easy tokens and reallocate saved FLOPs to deeper or wider computation on hard tokens. Despite compelling intuition, these mechanisms are rarely compared head-to-head under strict parameter parity, exact realized FLOPs accounting, multi-seed scaling, and real GPU throughput benchmarks. We conduct a controlled empirical study of 19~architectures across 50~full training runs ($\sim$4.07B bilingual tokens total) spanning fixed heterogeneous-depth MoE pools, annealed learnable depth, progressive early exit, unconstrained Adaptive Computation Time (ACT), whole-block early exit with Hybrid KV caching, and global or per-sequence dynamic width. Across our multi-seed scaling benchmark (12~models $\times$ 3~seeds at an exact 12.97~PF compute budget), we uncover three decisive findings for building fast and slow thinking in AI: (1)~under-trained single-seed runs ($\sim$20M tokens) produce severe false positives, as all adaptive reallocation designs beat Vanilla MoE at 2.6~PF yet flip permanently worse past a 20M$\rightarrow$30M crossover (0/3~seeds won at 100M tokens); (2)~whole-block early exit is the \emph{only} reallocation scheme that consistently learns genuine System-1/System-2 difficulty--compute correlation across all domains (Spearman $\rho \in [+0.17, +0.29]$), yet loses $+0.044$~nats NLL to uniform Block-Loop MoE due to shallow-floor concavity and irreducible aleatoric LM entropy; and (3)~fusing whole-block iterative looping (slow deliberation) with zero-compute skip routing (fast intuitive bypass) into \emph{Fast-Slow Loop-MoE} converts $\sim$18\% per-token FFN savings into $+22.4\%$ more training tokens and optimizer updates at matched 12.97~PF compute. Across all 3~seeds, Fast-Slow Loop-MoE sweeps all 11~rivals with the lowest validation loss ($2.9916 \pm 0.0010$; paired $p=0.015$ vs.\ Block-Loop MoE, $p=0.0015$ vs.\ Vanilla MoE), highest slow multi-step reasoning accuracy ($79.6 \pm 3.0\%$, including $70.5\%$ compositional arithmetic vs.\ $54.0\%$), and lowest peak VRAM (6,401~MB).
\par}

\vspace{5pt}
\noindent{\small\textit{Keywords: Fast and Slow Thinking, Mixture-of-Experts, Looped Transformers, Adaptive Computation, Zero-Compute Skipping, Scaling Laws}}

\vspace{6pt}

\section{Introduction}
\label{sec:intro}

\begin{figure}[t]
  \centering
  \includegraphics[width=\columnwidth]{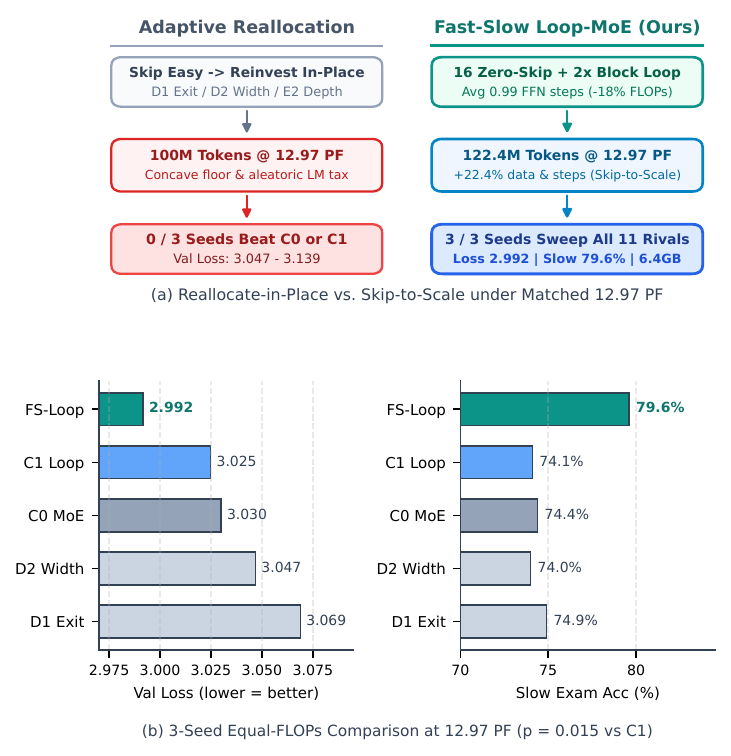}
  \caption{\textbf{How fast and slow thinking scales at matched 12.97~PF.} (a)~All six in-place reallocation schemes lose 0/3~seeds at 100M tokens due to shallow-floor concavity and aleatoric LM entropy, whereas Fast-Slow Loop-MoE pairs 16 zero-compute fast-skip slots with 2$\times$ slow whole-block looping to reinvest saved FLOPs into $+22.4\%$ more tokens and updates. (b)~3-seed mean validation loss and slow multi-step reasoning accuracy at exact 12.97~PF.}
  \label{fig:teaser}
\end{figure}

Standard Transformer language models \citep{vaswani2017attention} and sparse Mixture-of-Experts (MoE) architectures \citep{shazeer2017outrageously,fedus2022switch} allocate identical depth and active expert width to every token, whether it is a predictable punctuation mark or the decisive answer of a multi-step deduction. Inspired by dual-process theories of fast and slow thinking \citep{kahneman2011thinking}, two prominent lines of research attempt to move AI systems beyond uniform token compute:

\para{Adaptive compute reallocation.} A wide family of methods skips computation on easy tokens---via zero-compute slots, capacity early exit, or learned halting gates---and \emph{reinvests the saved FLOPs within the same token budget} to execute deeper iterative loops \citep{graves2016adaptive,raposo2024mixture,bae2025mor,wang2025coe} or wider concurrent expert mixtures on hard tokens.

\para{Whole-block looping and zero-compute skipping.} A second line separates the two primitives of fast and slow thinking: either repeating shared Transformer blocks uniformly to boost parameter efficiency and multi-step iterative reasoning \citep{dehghani2019universal,chen2026loopmoe,he2026loom}, or augmenting MoE layers with parameter-free zero-compute skip experts to reduce per-token FLOPs \citep{jin2025moepp}.

A fundamental empirical question lies at the heart of fast and slow thinking in AI: \emph{Under strict parameter parity and identical total training FLOPs, should compute saved by fast bypassing on easy tokens be reinvested in-place into deeper or wider slow computation on hard tokens, or cashed out into higher data throughput paired with uniform whole-block iterative looping?}

Answering this rigorously requires avoiding three common evaluation pitfalls: (i)~short, under-trained runs that mistake early optimization acceleration for scaling wins; (ii)~optimistic FLOPs estimates or dense masked skipping that fail to skip actual GPU matrix multiplications; and (iii)~selection bias from bucketing token difficulty using a single baseline model's own surprisal.

We build a unified PyTorch benchmark of \textbf{19~parameter-matched ($\sim$40.5M--41.9M) architectures} trained on an identical bilingual corpus (Chinese, English, Mathematics, and Controllable Fast/Slow Reasoning), paired with exact realized FLOPs accounting, unbiased cross-model surprisal bucketing, mechanistic difficulty--compute diagnostics, and CUDA-event micro-benchmarks on a single NVIDIA RTX~5080 (16GB VRAM). Our study comprises 14~exploration/ablation runs (24M~tokens) and 36~multi-seed scaling runs (12~models $\times$ 3~seeds at an exact 12.97~PF budget; $\sim$4.07B tokens total).

Our main contributions are as follows:
\begin{itemize}
  \item \textbf{Exposing the 20M$\rightarrow$30M false-positive crossover.} Every adaptive reallocation design tested---heterogeneous depth pools ($E_2$), looped heterogeneous pools ($C_1{+}E_2$), whole-block early exit ($D_1$), global dynamic width ($D_2$), per-sequence dynamic width ($D_{2\text{-PS}}$), and 2D width$\times$depth ($D_3$)---beats Vanilla MoE ($C_0$) at 2.6~PF ($\sim$20M tokens), yet \emph{every single one} crosses permanently above $C_0$ and Block-Loop MoE ($C_1$) past 30M tokens (0/3~seeds won at 100M tokens; \S\ref{sec:diag}).
  \item \textbf{Mechanistic autopsy of reallocation failures.} Across 3~seeds, we diagnose three distinct structural bottlenecks: shallow-floor concavity and irreducible aleatoric LM entropy in $D_1$ (the \emph{only} model learning genuine positive System~1/2 correlation across all domains); cross-domain budget hoarding in $D_2$ (synthetic reasoning hoards $3.77$ experts/token while starving Chinese to $1.63$); and extreme bimodal collapse in unbounded per-sequence gating $D_{2\text{-PS}}$ ($63.1\%$ starved at 0~experts, $30.4\%$ crammed at 6~experts; \S\ref{sec:diag}).
  \item \textbf{Fast-Slow Loop-MoE (\texttt{c1c2\_loop\_skip}).} Fusing the only two Pareto-frontier mechanisms---whole-block 2$\times$ looping ($C_1$) and zero-compute skip routing ($C_2$)---converts $\sim$18\% per-token FFN savings into $+22.4\%$ more training tokens and optimizer updates at matched 12.97~PF (Figure~\ref{fig:teaser}). Across all 3~seeds, Fast-Slow Loop-MoE sweeps all 11~rivals in validation loss ($2.9916 \pm 0.0010$, $p=0.015$ vs.\ $C_1$, $p=0.0015$ vs.\ $C_0$), slow multi-step reasoning ($79.6 \pm 3.0\%$; $70.5\%$ compositional arithmetic vs.\ $54.0\%$), and peak VRAM (6,401~MB; \S\ref{sec:results}).
  \item \textbf{Transparent optimization-dynamics analysis.} Forensic log inspection reveals an integrated learning-rate ($\sum\mathrm{LR}$) interaction under fixed-peak cosine schedules at equal FLOPs; we explicitly quantify both the schedule-independent skip-to-scale advantage ($-0.0627$~nats at 6.5~PF under identical short horizons) and the remaining LR-horizon sensitivity (\S\ref{sec:opt}).
\end{itemize}

\section{Related Work}
\label{sec:related}

\para{Sparse MoE, heterogeneous experts, and zero-compute skipping.}
Sparsely-gated MoE layers decouple parameter count from active FLOPs via Top-$K$ routing \citep{shazeer2017outrageously,fedus2022switch}, while auxiliary-loss-free bias updates balance expert load without gradient interference \citep{wang2024auxiliary}. Moving beyond uniform experts, HMoE \citep{wang2025hmoe} varies expert hidden width, Chain-of-Experts (CoE) \citep{wang2025coe} chains sequential intra-layer expert hops at fixed step counts, and MoE++ \citep{jin2025moepp} introduces parameter-free zero-computation experts (zero, copy, constant) so simple tokens bypass FFN matmuls entirely. While MoE++ cuts per-token FLOPs, it does not combine skipping with whole-block iterative recurrence.

\para{Looped Transformers and adaptive depth.}
Weight-tied recurrence across Transformer blocks dates back to Universal Transformers \citep{dehghani2019universal} and Adaptive Computation Time \citep{graves2016adaptive}. Recent works scale whole-block looped MoE architectures via per-iteration normalization, independent loop routers, and input-anchor injection---notably LoopMoE \citep{chen2026loopmoe} and LOOM \citep{he2026loom}---while LoopTitan \citep{tian2026looptitan} cautions that residual scaling can confound optimizer comparisons with non-looped baselines (a control we explicitly test in Appendix~\ref{app:phase1}). On token-adaptive depth, Mixture-of-Depths (MoD) \citep{raposo2024mixture} enforces fixed per-sequence Top-$K$ capacity to skip blocks, and Mixture-of-Recursions (MoR) \citep{bae2025mor} pairs recursive weight sharing with dynamic token-level exit in dense Transformers. To our knowledge, no prior study systematically compares intra-layer heterogeneous depth, annealed learnable depth, progressive early exit, free ACT, whole-block early exit with Hybrid KV caching, dynamic width, and whole-block loop-plus-skip fusion within one strictly parameter- and FLOPs-matched multi-seed codebase.

\section{Method}
\label{sec:method}

\begin{figure*}[t]
  \centering
  \includegraphics[width=\textwidth]{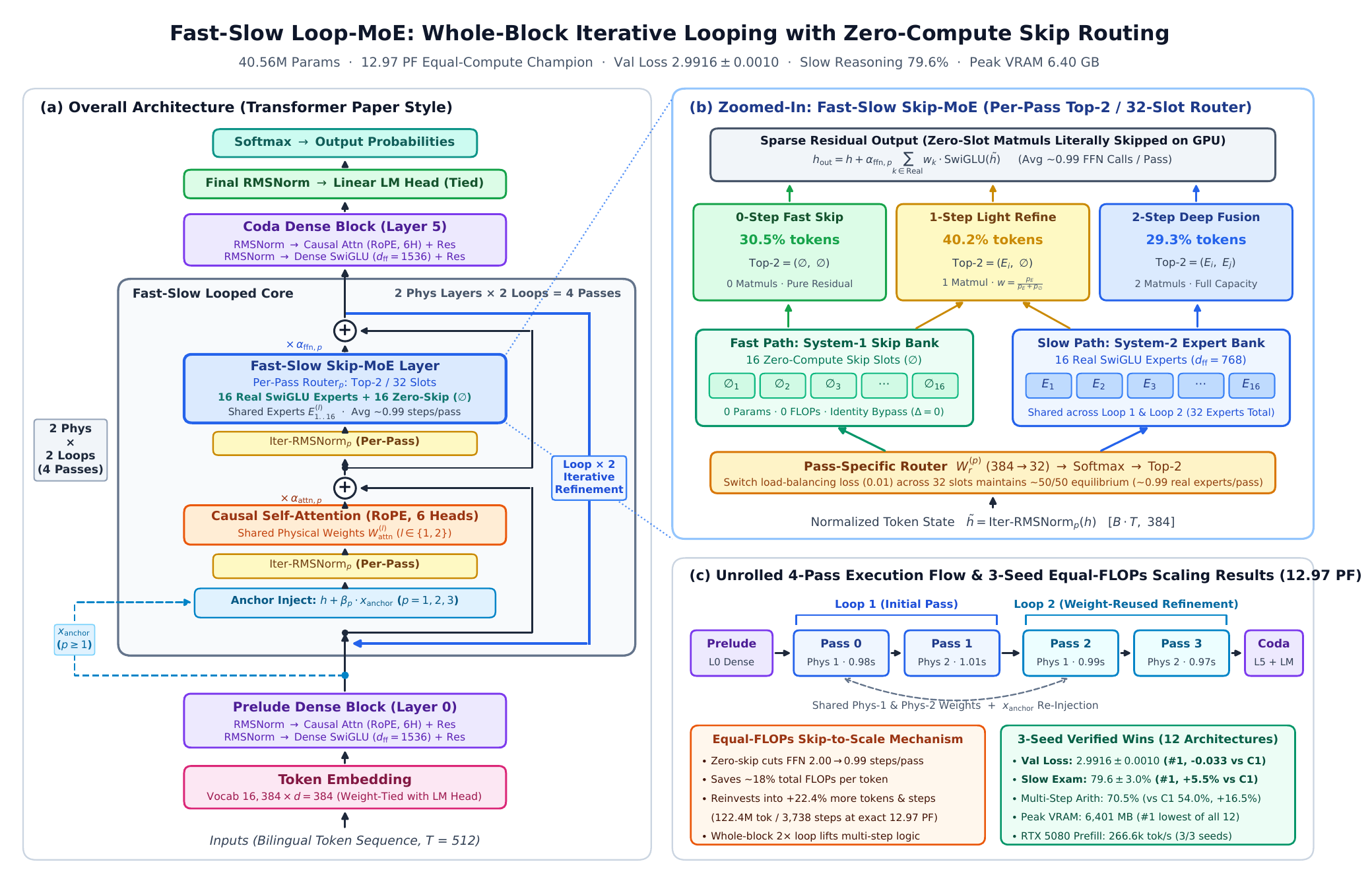}
  \caption{\textbf{Fast-Slow Loop-MoE architecture.} \textbf{(a)}~Overall macro structure in classic Transformer paper style: 2 physical core blocks execute for 2 loops (4 passes total) with shared Attention and 16 shared SwiGLU experts per physical layer (32 core experts total, 40.56M parameters), per-pass $\mathrm{Iter\text{-}RMSNorm}_p$, independent pass routers, and input-anchor re-injection $\beta_p x_{\text{anchor}}$. \textbf{(b)}~Zoomed-in Fast-Slow Skip-MoE layer: each pass selects Top-2 out of 32 slots (16 zero-compute skip slots $\varnothing$ forming the System-1 fast bank + 16 real SwiGLU experts forming the System-2 slow bank), yielding three sparse execution paths measured across 3~seeds ($30.5\%$ 0-step, $40.2\%$ 1-step, $29.3\%$ 2-step). \textbf{(c)}~Unrolled 4-pass execution flow and 3-seed equal-FLOPs scaling dividend at 12.97~PF.}
  \label{fig:arch}
\end{figure*}

\subsection{Unified Parameter-Matched Backbone}
All 19~architectures share a 6-effective-layer Transformer skeleton totaling $\sim$40.5M--41.9M parameters: a weight-tied 16,384-vocabulary Byte-Level BPE embedding ($d_{\text{model}}=384$, 6.29M parameters), a dense \texttt{Prelude} block (Layer~0, $d_{\text{ff,dense}}=1536$, matching active Top-2 FFN FLOPs), \textbf{4 effective core MoE passes} containing exactly \textbf{32 physical SwiGLU core experts} ($d_{\text{ff}}=768$, 0.88M parameters/expert; \citealp{shazeer2020glu}), a dense \texttt{Coda} block (Layer~5), final RMSNorm \citep{zhang2019root}, and a tied LM head. Every attention module uses 6~heads ($d_{\text{head}}=64$), Rotary Position Embeddings \citep{su2024roformer}, and FlashAttention-backed causal SDPA. Keeping Layer~0 and Layer~5 dense ensures initial token encoding and final vocabulary projection are never corrupted by zero-compute skipping.

\subsection{Fast-Slow Loop-MoE (\texttt{c1c2\_loop\_skip})}
Figure~\ref{fig:arch} details \textbf{Fast-Slow Loop-MoE}, which fuses the only two mechanisms lying on the empirical equal-FLOPs Pareto frontier: whole-block iterative looping ($C_1$) and zero-compute skip routing ($C_2$).

\para{Whole-block iterative core.}
Instead of 4 distinct physical layers of 8 experts each, we parameterize the core with $L_{\text{phys}}=2$ physical layers repeated for $R=2$ sequential loops ($P = L_{\text{phys}} R = 4$ passes, $p \in \{0,1,2,3\}$, physical layer $l = p \bmod 2$). Each physical layer holds $E_{\text{real}}=16$ real SwiGLU experts (exact 32-expert budget, 40.56M total parameters). Let $x_{\text{anchor}} \in \mathbb{R}^{B \times T \times d}$ denote the Layer~0 (Prelude) output and $h^{(0)} = x_{\text{anchor}}$. Following the stabilization recipe of \citet{chen2026loopmoe} and \citet{he2026loom}, pass $p$ updates the residual stream as:
\begin{align}
  u^{(p)} &= \begin{cases} h^{(p)} & p = 0, \\ h^{(p)} + \beta_p \, x_{\text{anchor}} & p \ge 1, \end{cases} \label{eq:anchor}\\
  \hat{h}^{(p)} &= h^{(p)} + \alpha_{\text{attn},p}\,\mathrm{Attn}^{(l)}\!\big(\mathrm{Norm}_{\text{a},p}(u^{(p)})\big), \label{eq:attn}\\
  h^{(p+1)} &= \hat{h}^{(p)} + \alpha_{\text{ffn},p}\,\mathrm{FS\text{-}MoE}_p^{(l)}\!\big(\mathrm{Norm}_{\text{f},p}(\hat{h}^{(p)})\big), \label{eq:ffn}
\end{align}
where learnable per-pass scales $\alpha_{\text{attn},p}, \alpha_{\text{ffn},p}$ initialize to $1/\sqrt{2}$ and $\beta_p$ initializes to $0.1$. Heavy weights ($W_{\text{attn}}^{(l)}, E_{1..16}^{(l)}$) are shared across loops, whereas norms, routers, and residual scalars remain pass-specific to break iteration symmetry.

\para{Zero-compute skip routing (System-1 vs.\ System-2).}
In pass $p$, each normalized token state $\tilde{h} \in \mathbb{R}^d$ passes through a pass-specific linear router $W_r^{(p)} \in \mathbb{R}^{32 \times d}$ over $S = 32$ slots comprising $16$ real SwiGLU experts ($e \in \{0,\dots,15\}$) and $16$ parameter-free zero-compute skip slots ($e \in \{16,\dots,31\}$). Softmax probabilities $q = \mathrm{Softmax}(W_r^{(p)}\tilde{h})$ pick Top-2 indices $\mathcal{I} = \{i_1, i_2\}$ with renormalized weights $w_j = q_{i_j}/(q_{i_1}+q_{i_2})$. Sparse GPU dispatch executes \emph{only} real experts:
\begin{equation}
  \mathrm{FS\text{-}MoE}_p^{(l)}(\tilde{h}) = \sum_{j \in \{1,2\}:\; i_j < 16} w_j \cdot \mathrm{SwiGLU}_{i_j}^{(l)}(\tilde{h}).
  \label{eq:skip_moe}
\end{equation}
Zero-compute slots execute zero matrix multiplications. A lightweight Switch load-balancing loss $\mathcal{L}_{\text{bal}} = S \sum_{s=1}^S f_s P_s$ (coefficient $0.01$; \citealp{fedus2022switch}) applied symmetrically over all 32~slots maintains a natural $\sim$50/50 equilibrium ($\bar{s} \approx 0.99$ real experts/pass). When a token picks one real expert and one zero slot ($40.2\%$ of passes), normalizing across $(q_{i_1}+q_{i_2})$ smoothly attenuates the expert contribution proportionally to skip confidence.

\subsection{Exact FLOPs Accounting and Architecture Taxonomy}
At every step, we track the exact realized mean core FFN steps per token $\bar{s}$ and compute $3\times$ forward-plus-backward matmul FLOPs:
\begin{equation}
  \begin{aligned}
    \mathrm{FLOPs}_{\text{tok}}(\bar{s}) = 3\Big[ &L(8 d^2 + 2 T d) + 12 d\, d_{\text{ff,dense}} \\
    &+ 24 \bar{s}\, d\, d_{\text{ff}} + 2 d V \Big].
  \end{aligned}
  \label{eq:flops}
\end{equation}
This gives $129.76\text{M}$ FLOPs/token at $\bar{s}=2.00$ ($12.973$~PF over 100M tokens) and $\sim$$106.0\text{M}$ FLOPs/token at $\bar{s}\approx 0.99$ ($\sim$18.3\% total FLOPs saved per token). Under our \textbf{Equal-FLOPs protocol} (\texttt{{-}{-}target\_flops 12.9729e15}), both cosine LR progress and the 10~validation checkpoints align strictly to cumulative FLOPs $C / C_{\text{target}}$, terminating at exact 12.97~PF.

Across our study, we compare 19~parameter-matched architectures spanning 6~families (complete specification in Appendix~\ref{app:taxonomy}, Table~\ref{tab:taxonomy}): (1)~uniform baselines ($C_0, C_{0\text{-s05}}, C_1, C_2$); (2)~our proposed \textbf{Fast-Slow Loop-MoE}; (3)~fixed heterogeneous depth pools ($E_2, E_{2\text{-R}}, C_1{+}E_2$); (4)~annealed learnable depth and progressive early exit ($E_{3a}, E_{3b\text{-in}}, E_{3b\text{-ex}}$); (5)~unconstrained ACT ($E_{4\text{-inA}}, E_{4\text{-inF}}, E_{4\text{-exA}}, E_{4\text{-v2}}$); and (6)~whole-block early exit with Hybrid KV caching ($D_1$), global and per-sequence dynamic width ($D_2, D_{2\text{-PS}}$), and 2D width$\times$depth ($D_3$).

\section{Experiments}
\label{sec:exp}

\begin{figure*}[t]
  \centering
  \includegraphics[width=\textwidth]{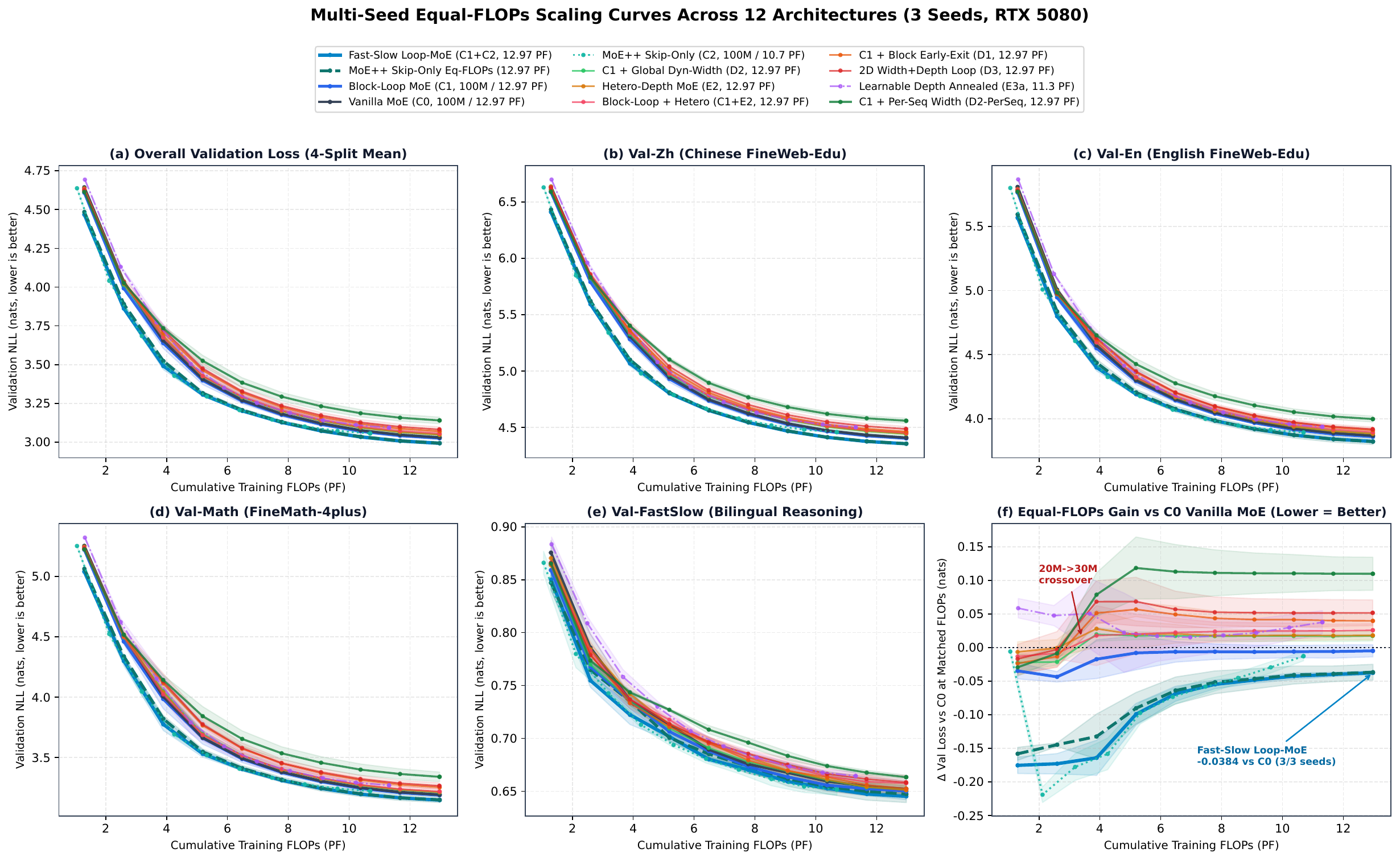}
  \caption{\textbf{Multi-seed equal-FLOPs scaling curves across all 12~Stage~1 architectures (3~seeds, $\pm 1\sigma$ shaded bands).} Panels~(a)--(e) plot held-out validation NLL versus cumulative training FLOPs across all splits. Panel~(f) plots exact FLOPs-aligned $\Delta$ Val Loss vs.\ $C_0$ Vanilla MoE: past the 20M$\rightarrow$30M crossover (2.6$\rightarrow$3.9~PF), all adaptive compute-reallocation schemes degrade permanently above $C_0$, whereas Fast-Slow Loop-MoE and MoE++ Eq-FLOPs stay strictly superior throughout.}
  \label{fig:scaling}
\end{figure*}

Our experiments address four concrete questions:
\begin{itemize}
  \item Does Fast-Slow Loop-MoE beat both uniform baselines ($C_0, C_1$) and non-looped MoE++ at matched 12.97~PF? (\S\ref{sec:results})
  \item Do under-trained 20M-token wins for adaptive reallocation hold at 100M multi-seed scale? (\S\ref{sec:diag})
  \item What exact mechanisms cause whole-block early exit ($D_1$) and dynamic width ($D_2, D_{2\text{-PS}}$) to lose on LM NLL? (\S\ref{sec:diag})
  \item How sensitive are equal-FLOPs comparisons to learning-rate horizon and $\sum\mathrm{LR}$? (\S\ref{sec:opt})
\end{itemize}

\subsection{Experimental Setup}
\label{sec:setup}

\para{Bilingual high-variance corpus.}
We stream a strictly leakage-free 120M-token training corpus and 5.4M-token held-out validation suite from disjoint Parquet row groups: 45\% Chinese web text (\texttt{Fineweb-Edu-Chinese-V2.1}, 54M train / 1.5M val), 30\% English web text (\texttt{FineWeb-Edu}; \citealp{penedo2024fineweb}, 36M train / 1.5M val), 15\% mathematics (\texttt{FineMath-4plus}, 18M train / 1.2M val), and 10\% procedural bilingual Fast/Slow reasoning text (12M train / 1.2M val). All runs share one 16,384-vocab Byte-Level BPE tokenizer and identical packed sequence order (\texttt{seq\_len = 512}) per seed.

\para{Four-dimension evaluation protocol.}
(1)~\emph{Language modeling \& unbiased bucketing:} held-out NLL across all four splits plus Easy~50\%, Mid~30\%, and Hard~20\% surprisal buckets defined by the \textbf{cross-model mean surprisal} (eliminating the $+0.16$-nat regression-to-the-mean bias against $C_0$ that occurs under single-model bucketing). (2)~\emph{Bilingual Fast/Slow Exam (1,200 items):} 600 Fast items (1-step arithmetic, lookup, copy) and 600 Slow items across 4-hop pointer chains (\texttt{chain\_hop}), 3-step state tracking (\texttt{state\_trace}), and nested multi-operator arithmetic (\texttt{arith\_multi}), logging exact-match accuracy and answer-vs-filler compute. (3)~\emph{Mechanistic diagnostics:} per-domain Spearman $\rho(\text{compute}, \text{surprisal})$, discrete step histograms, and deep-loop relative updates $\|\Delta h_t\|_2 / \|h_{t-1}\|_2$. (4)~\emph{Real GPU efficiency:} CUDA-event prefill throughput ($B=16, T=512$) and peak VRAM on an NVIDIA RTX~5080 (16GB, PyTorch~2.8.0+cu128, BF16).

\para{Training budget and seeds.}
All Stage~1 models train with fused AdamW ($\beta_1=0.9, \beta_2=0.95$, weight decay $0.1$, grad clip $1.0$), peak LR $6\times 10^{-4}$ (5\% warmup, cosine decay to $6\times 10^{-5}$), batch size $32 \times 2 \times 512 = 32,768$ tokens/step, and three seeds (\texttt{42, 1337, 2026}). Standard $2.0\times$ models train for 3,051~steps (100.0M tokens, 12.973~PF); Equal-FLOPs skip models ($C_2\text{-EqFLOPs}$ and Fast-Slow Loop-MoE) train to exact 12.973~PF ($\sim$121.5M--122.4M tokens, $\sim$3,700~steps).

\subsection{Main Multi-Seed Scaling Results (12.97~PF)}
\label{sec:results}

\begin{table*}[t]
  \centering
  \scriptsize
  \setlength{\tabcolsep}{4.2pt}
  \begin{tabular}{@{}lcccccccccc@{}}
    \toprule
    \textbf{Architecture} & \textbf{Params} & \textbf{FLOPs (Tok)} & \textbf{Val Loss $\downarrow$} & \textbf{$\Delta$ vs $C_0$} & \textbf{>$C_1$} & \textbf{Val-Zh} & \textbf{Val-En} & \textbf{Val-Math} & \textbf{Val-FS} & \textbf{Hard20} \\
    \midrule
    \textbf{Fast-Slow Loop-MoE} & 40.56M & 12.97 PF (122.4M) & \textbf{2.9916 $\pm$ 0.0010} & \textbf{$-$0.0384} & \textbf{3/3} & \textbf{4.3312} & \underline{3.8241} & \textbf{3.1661} & \textbf{0.6449} & \textbf{7.7161} \\
    MoE++ Eq-FLOPs ($D_{1A}$) & 41.72M & 12.97 PF (121.5M) & \underline{2.9926 $\pm$ 0.0087} & \underline{$-$0.0374} & \textbf{3/3} & \underline{4.3324} & \textbf{3.8224} & \underline{3.1685} & \underline{0.6470} & \underline{7.7243} \\
    $C_1$ Block-Loop MoE & 40.53M & 12.97 PF (100.0M) & 3.0248 $\pm$ 0.0072 & $-$0.0051 & --- & 4.3810 & 3.8610 & 3.2076 & 0.6495 & 7.7642 \\
    $C_0$ Vanilla MoE & 41.71M & 12.97 PF (100.0M) & 3.0299 $\pm$ 0.0035 & $+$0.0000 & 1/3 & 4.3869 & 3.8691 & 3.2120 & 0.6518 & 7.7638 \\
    \midrule
    $D_2$ Global Dyn-Width & 40.53M & 12.97 PF (100.0M) & 3.0468 $\pm$ 0.0096 & $+$0.0169 & 0/3 & 4.4204 & 3.8852 & 3.2307 & 0.6510 & 7.7936 \\
    $E_2$ Hetero-Depth MoE & 41.73M & 12.97 PF (100.0M) & 3.0475 $\pm$ 0.0042 & $+$0.0175 & 0/3 & 4.4235 & 3.8838 & 3.2319 & 0.6507 & 7.7998 \\
    $C_1{+}E_2$ Loop+Hetero & 40.58M & 12.97 PF (100.0M) & 3.0556 $\pm$ 0.0103 & $+$0.0256 & 0/3 & 4.4310 & 3.8962 & 3.2378 & 0.6572 & 7.7999 \\
    $C_2$ MoE++ (100M tok) & 41.72M & \textbf{10.69 PF} (100.0M) & 3.0558 $\pm$ 0.0036 & $+$0.0259 & 0/3 & 4.4359 & 3.8950 & 3.2411 & 0.6513 & 7.8076 \\
    $D_1$ Block Early-Exit & 40.56M & 12.97 PF (100.0M) & 3.0688 $\pm$ 0.0099 & $+$0.0389 & 0/3 & 4.4384 & 3.9125 & 3.2724 & 0.6518 & 7.7981 \\
    $D_3$ 2D Width+Depth & 40.56M & 12.97 PF (100.0M) & 3.0811 $\pm$ 0.0170 & $+$0.0512 & 0/3 & 4.4631 & 3.9200 & 3.2835 & 0.6579 & 7.8174 \\
    $E_{3a}$ Annealed Depth & 41.76M & 11.31 PF (100.0M) & 3.0925 $\pm$ 0.0145 & $+$0.0625 & 0/3 & 4.4796 & 3.9386 & 3.2876 & 0.6639 & 7.8390 \\
    $D_{2\text{-PS}}$ Per-Seq Width & 40.53M & 12.97 PF (100.0M) & 3.1390 $\pm$ 0.0212 & $+$0.1091 & 0/3 & 4.5365 & 4.0001 & 3.3563 & 0.6631 & 7.8540 \\
    \bottomrule
  \end{tabular}
  \caption{\textbf{Stage~1 multi-seed equal-compute language modeling benchmark (12~models $\times$ 3~seeds, RTX~5080).} Mean $\pm$ Std across seeds \texttt{42, 1337, 2026}. Best values are \textbf{bold}; second best \underline{underlined}. Only Fast-Slow Loop-MoE and MoE++ Eq-FLOPs beat both $C_0$ and $C_1$ across all 3~seeds.}
  \label{tab:main_lm}
\end{table*}

\begin{table*}[t]
  \centering
  \scriptsize
  \setlength{\tabcolsep}{5.2pt}
  \begin{tabular}{@{}lcccccccc@{}}
    \toprule
    \textbf{Architecture} & \textbf{Fast Acc (\%)} & \textbf{Slow Acc (\%)} & \textbf{Chain-Hop} & \textbf{State-Trace} & \textbf{Multi-Arith} & \textbf{Train (k/s)} & \textbf{Prefill (k/s)} & \textbf{VRAM (MB)} \\
    \midrule
    \textbf{Fast-Slow Loop-MoE} & 95.1 $\pm$ 4.8 & \textbf{79.6 $\pm$ 3.0} & 100.0 & \underline{59.8} & \textbf{70.5} & 150.3 & 266.6 & \textbf{6,401} \\
    MoE++ Eq-FLOPs ($D_{1A}$) & \underline{96.3 $\pm$ 5.9} & \underline{77.8 $\pm$ 3.6} & 100.0 & \textbf{61.3} & \underline{56.1} & \underline{173.5} & 314.6 & 6,492 \\
    $C_1$ Block-Loop MoE & 95.8 $\pm$ 6.6 & 74.1 $\pm$ 1.7 & 100.0 & 53.8 & 54.0 & 158.6 & 275.4 & 6,764 \\
    $C_0$ Vanilla MoE & 95.9 $\pm$ 6.1 & 74.4 $\pm$ 0.1 & 100.0 & 53.6 & 54.0 & 173.0 & \textbf{331.4} & 7,047 \\
    \midrule
    $D_2$ Global Dyn-Width & 95.4 $\pm$ 6.9 & 74.0 $\pm$ 2.5 & 100.0 & 53.6 & 53.0 & 140.1 & 246.5 & 7,098 \\
    $E_2$ Hetero-Depth MoE & \textbf{96.5 $\pm$ 4.6} & 72.6 $\pm$ 1.4 & 100.0 & 48.2 & 52.5 & 139.1 & 258.4 & 7,262 \\
    $C_1{+}E_2$ Loop+Hetero & 89.7 $\pm$ 1.2 & 73.5 $\pm$ 2.8 & 100.0 & 52.9 & 52.8 & 86.1 & 140.0 & 8,056 \\
    $C_2$ MoE++ (100M tok) & 95.4 $\pm$ 6.5 & 74.3 $\pm$ 2.8 & 100.0 & 58.0 & 49.4 & \textbf{184.5} & \underline{324.5} & \underline{6,475} \\
    $D_1$ Block Early-Exit & 92.7 $\pm$ 5.0 & 74.9 $\pm$ 5.1 & 100.0 & 55.8 & 54.9 & 92.2 & 135.7 & 6,994 \\
    $D_3$ 2D Width+Depth & 87.4 $\pm$ 2.0 & 72.9 $\pm$ 4.8 & 100.0 & 55.8 & 47.7 & 80.6 & 121.9 & 7,229 \\
    $E_{3a}$ Annealed Depth & 88.2 $\pm$ 2.3 & 68.7 $\pm$ 1.8 & 100.0 & 45.1 & 41.0 & 138.2 & 327.0 & 10,836 \\
    $D_{2\text{-PS}}$ Per-Seq Width & 91.7 $\pm$ 3.5 & 67.6 $\pm$ 3.1 & 100.0 & 40.2 & 38.6 & 138.0 & 242.0 & 6,828 \\
    \bottomrule
  \end{tabular}
  \caption{\textbf{Bilingual Fast/Slow exam accuracy and real RTX~5080 hardware efficiency (3-seed Mean $\pm$ Std).} Fast-Slow Loop-MoE achieves the highest slow reasoning accuracy ($79.6\%$), a $+16.5\%$ leap on Multi-Step Arithmetic ($70.5\%$ vs.\ $54.0\%$), and the lowest peak VRAM (6,401~MB).}
  \label{tab:main_exam}
\end{table*}

\begin{figure*}[t]
  \centering
  \includegraphics[width=\textwidth]{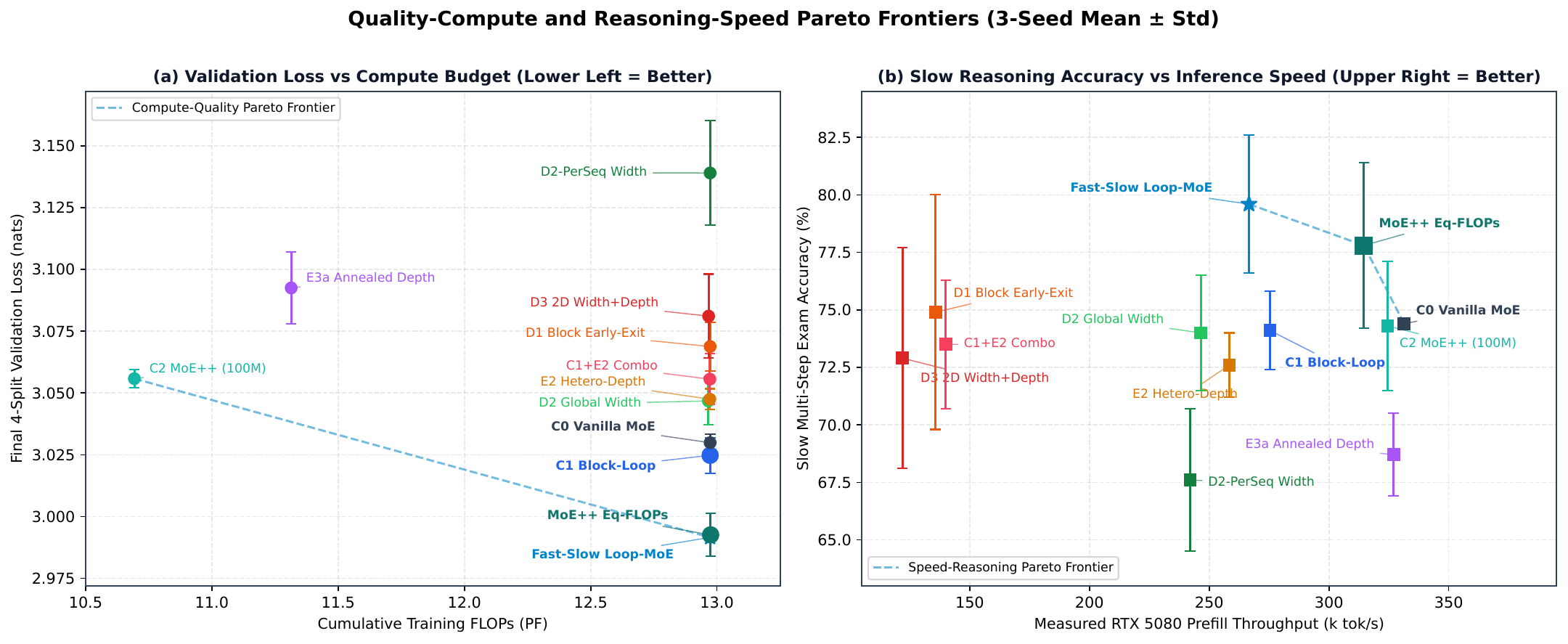}
  \caption{\textbf{Quality--compute and reasoning--speed Pareto frontiers (3-seed Mean $\pm$ Std).} \textbf{(a)}~Fast-Slow Loop-MoE and MoE++ Eq-FLOPs establish a sharp new lower bound in validation loss at 12.97~PF ($2.9916$ vs.\ $3.0248$ for $C_1$). \textbf{(b)}~On real RTX~5080 prefill throughput versus slow multi-step reasoning accuracy, Fast-Slow Loop-MoE ($79.6\%$, $266.6\text{k tok/s}$) and MoE++ Eq-FLOPs ($77.8\%$, $314.6\text{k tok/s}$) dominate the upper-right Pareto frontier.}
  \label{fig:pareto}
\end{figure*}

Tables~\ref{tab:main_lm}--\ref{tab:main_exam} and Figures~\ref{fig:scaling}--\ref{fig:pareto} report the full 12-model $\times$ 3-seed results.

\para{Fast-Slow Loop-MoE sweeps all 11 rivals at 12.97~PF.}
Fast-Slow Loop-MoE attains the lowest 3-seed validation loss (\textbf{$2.9916 \pm 0.0010$}; individual seeds: $2.9922 / 2.9921 / 2.9904$), beating $C_1$ ($3.0248$) by $-0.0332$~nats (two-sided paired $t(2)=-8.11, p=0.015$) and $C_0$ ($3.0299$) by $-0.0384$~nats (paired $t(2)=-25.46, p=0.0015$), while using fewer parameters (40.56M vs.\ 41.72M) and the lowest peak VRAM (6,401~MB) across all 12~models.

\para{Whole-block looping adds stability and compositional reasoning synergy.}
Comparing Fast-Slow Loop-MoE directly against non-looped \textbf{MoE++ Eq-FLOPs} ($2.9926 \pm 0.0087$) isolates the net contribution of whole-block 2$\times$ looping:
\begin{enumerate}
  \item \textbf{8.7$\times$ lower cross-seed variance:} standard deviation drops from $\pm 0.0087$ to $\pm 0.0010$ across independent seeds.
  \item \textbf{Large compositional reasoning jump:} Slow Exam accuracy climbs to \textbf{$79.6 \pm 3.0\%$} (seeds: $80.2\% / 76.3\% / 82.2\%$) vs.\ $77.8\%$ for MoE++ Eq-FLOPs and $74.1\%$ for $C_1$ ($3/3$~seeds higher than both $C_0$ and $C_1$). The gain concentrates in \textbf{multi-step compositional arithmetic} (\texttt{arith\_multi}), where Fast-Slow Loop-MoE reaches \textbf{$70.5\%$} versus $56.1\%$ for MoE++ Eq-FLOPs ($+14.4\%$) and $54.0\%$ for $C_1$ and $C_0$ ($+16.5\%$).
\end{enumerate}

\para{Uniform $C_1$ and $C_0$ beat every reallocation model at 100M tokens.}
Restricting strictly to 100M-token runs at 12.97~PF, uniform $C_1$ ($3.0248$) and $C_0$ ($3.0299$) defeat all six reallocation models on $3/3$~seeds: $D_2$ ($+0.0169$), $E_2$ ($+0.0175$), $C_1{+}E_2$ ($+0.0256$), $D_1$ ($+0.0389$), $D_3$ ($+0.0512$), and $D_{2\text{-PS}}$ ($+0.1091$). Meanwhile, $C_2$ (100M tokens, 10.69~PF) achieves $3.0558$ with 18\% less compute and lies strictly below $C_1$ and $C_0$ across the entire $1\rightarrow 10.7$~PF curve (Figure~\ref{fig:scaling}).

\subsection{Mechanistic Diagnostics and Ablations}
\label{sec:diag}

\begin{figure*}[t]
  \centering
  \includegraphics[width=\textwidth]{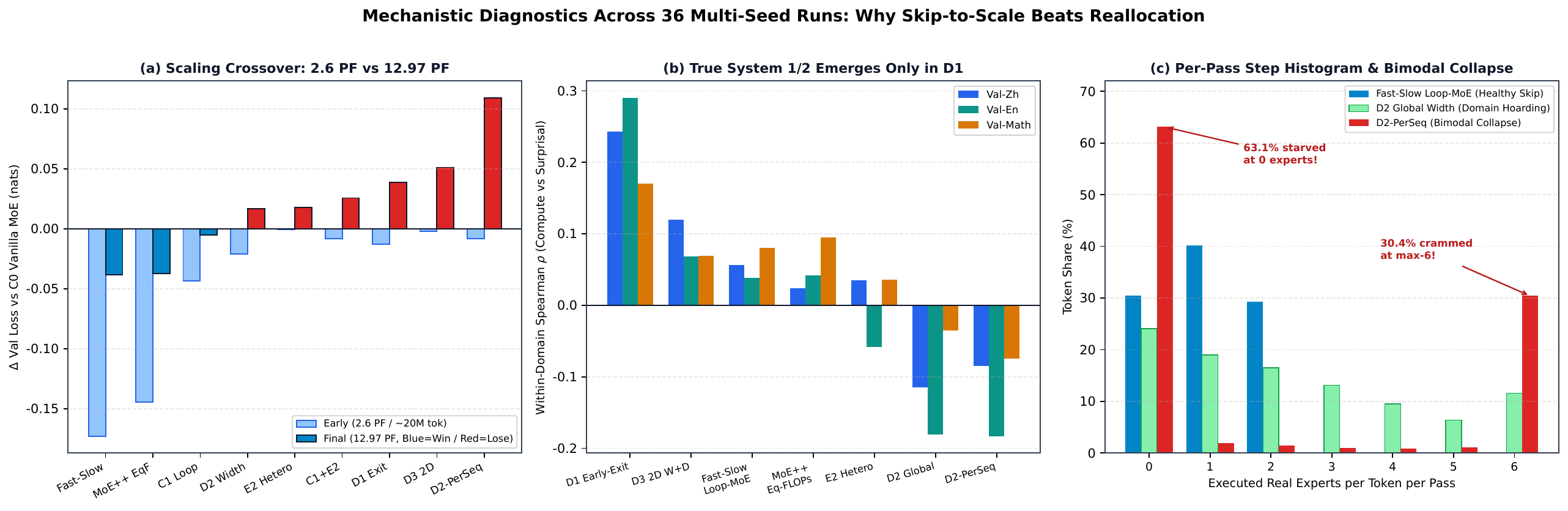}
  \caption{\textbf{Mechanistic autopsy across 36 multi-seed runs.} \textbf{(a)}~Early (2.6~PF / $\sim$20M tokens) vs.\ final (12.97~PF) $\Delta$ Val Loss vs.\ $C_0$: every adaptive reallocation method wins early and flips negative at scale. \textbf{(b)}~Within-domain 3-seed Spearman $\rho$: only $D_1$ (whole-block early exit) learns strong positive difficulty--compute correlation across all domains ($+0.17$ to $+0.29$), yet still loses NLL. \textbf{(c)}~Executed expert histograms: Fast-Slow Loop-MoE maintains a balanced $\{0,1,2\}$ profile, whereas unbounded per-sequence gating ($D_{2\text{-PS}}$) suffers extreme bimodal collapse ($63.1\%$ at 0~experts, $30.4\%$ at 6~experts).}
  \label{fig:mech}
\end{figure*}

\begin{table}[t]
  \centering
  \scriptsize
  \setlength{\tabcolsep}{3.0pt}
  \begin{tabular}{@{}lcccc@{}}
    \toprule
    \textbf{Model} & \textbf{$\rho$ (Zh/En/Ma)} & \textbf{E50/H20 D} & \textbf{E50/M30 Loss} & \textbf{H20 Loss} \\
    \midrule
    \textbf{FS-Loop} & ${+}.06/{+}.04/{+}.08$ & $1.12/0.84$ & \textbf{0.631}/\underline{3.776} & \textbf{7.716} \\
    MoE++ EqF & ${+}.02/{+}.04/{+}.10$ & $1.13/0.90$ & \underline{0.632}/\textbf{3.773} & \underline{7.724} \\
    $C_1$ Loop & $0/0/0$ & $2.00/2.00$ & $0.645/3.832$ & $7.764$ \\
    $D_1$ Exit & $\mathbf{{+}.24/{+}.29/{+}.17}$ & $\mathbf{1.82/2.36}$ & $0.681/3.896$ & $7.798$ \\
    $D_2$ Width & ${-}.12/{-}.18/{-}.04$ & $2.77/1.68$ & $0.655/3.868$ & $7.794$ \\
    $D_{2\text{-PS}}$ & ${-}.09/{-}.18/{-}.08$ & $2.10/1.78$ & $0.736/4.000$ & $7.854$ \\
    \bottomrule
  \end{tabular}
  \caption{\textbf{3-seed mechanistic diagnostics.} Within-domain Spearman $\rho$, Easy50 vs.\ Hard20 depth, and surprisal-bucketed NLL. Only $D_1$ learns positive System~1/2 allocation, yet loses across every NLL bucket.}
  \label{tab:mech}
\end{table}

\para{The 20M$\rightarrow$30M false-positive crossover.}
Figure~\ref{fig:scaling}(f) and Figure~\ref{fig:mech}(a) expose why short-horizon evaluations mislead: at 2.6~PF ($\sim$20M tokens), all six reallocation models ($D_2, D_1, C_1{+}E_2, D_{2\text{-PS}}, D_3, E_2$) outperform $C_0$. Past 30M tokens, every reallocation curve inflects upward and stays permanently worse through 100M tokens. Our Phase~1 exploration controls (14~models at 24M tokens; Appendix~\ref{app:phase1}, Table~\ref{tab:phase1}) further confirm that: (i)~residual-scale control $C_{0\text{-s05}}$ ($4.2926$ vs.\ $4.2819$) rules out the LoopTitan \citep{tian2026looptitan} optimizer artifact; (ii)~$E_2$ beats random-depth $E_{2\text{-R}}$ at 24M ($4.2411$ vs.\ $4.3265$) yet still fails to scale past $C_0$/$C_1$ at 100M; (iii)~$E_{3a}$ collapses to \texttt{[1]*8} on $3/3$~seeds; and (iv)~unconstrained ACT ($E_4$) executes active deep updates ($\|\Delta h_t\|/\|h_{t-1}\| \in [0.10, 0.49]$) but suffers $7\times$--$15\times$ GPU slowdown ($26.3\text{k}$--$71.9\text{k tok/s}$).

\para{Why genuine System~1/2 in $D_1$ still loses on LM NLL.}
Table~\ref{tab:mech} and Figure~\ref{fig:mech}(b) show that \textbf{$D_1$ is the only model learning strong, consistent positive difficulty--compute correlation across all 3~seeds}: $\rho_{\text{Zh}}=+0.242$, $\rho_{\text{En}}=+0.290$, $\rho_{\text{Math}}=+0.170$, giving Hard~20\% tokens $2.36$ average loops vs.\ $1.82$ for Easy~50\% ($\Delta=+0.54$). Yet $D_1$ loses to $C_1$ on \emph{every} bucket: Easy~50\% ($+0.036$), Mid~30\% ($+0.064$), and Hard~20\% ($+0.034$ despite extra loops). Two structural effects explain this: (1)~by \textbf{Jensen's inequality on a concave depth--loss curve}, capping 50\% of tokens at Loop~1 (only 4 total layers) hurts Easy/Medium tokens far more than adding Loops~3--4 to 25\% helps; (2)~high-surprisal LM tokens are dominated by \textbf{irreducible aleatoric entropy} (rare nouns, open lexical choices) rather than computational difficulty, while attending to frozen Loop-1 KV states of exited tokens degrades context quality and halves prefill throughput ($275.4\text{k}\rightarrow 135.7\text{k tok/s}$).

\para{Dynamic width failures: hoarding vs.\ bimodal collapse.}
In $D_2$, a shared global Sigmoid threshold causes severe \textbf{cross-domain hoarding}: \texttt{Val-FastSlow} consumes $3.77$ experts/token while starving \texttt{Val-Zh} ($1.63$) and \texttt{Val-Math} ($1.74$), yielding inverted within-domain correlations ($\rho_{\text{Zh}}=-0.115, \rho_{\text{En}}=-0.181$). Enforcing exact per-sequence Top-$2T$ quotas ($D_{2\text{-PS}}$) eliminates cross-domain hoarding ($2.00$ across all four domains), but Figure~\ref{fig:mech}(c) exposes \textbf{bimodal collapse} on $3/3$~seeds: unbounded growth in the scalar token gate $g$ overwhelms the rank-decay prior, pushing \textbf{$63.1\%$} of tokens to 0~experts and \textbf{$30.4\%$} to max-6 experts ($3.1390$ Val Loss, $67.6\%$ Slow Acc).

\para{Unifying principle.}
Aligned with compute-optimal scaling \citep{hoffmann2022training}, \emph{skipping redundant FFN computation on easy tokens pays off not when reinvested in-place into deeper/wider computation on aleatorically hard LM tokens, but when converted into higher token throughput and optimization steps (\textbf{Skip-to-Scale}), combined with uniform whole-block iterative looping to preserve multi-step reasoning.}

\subsection{Optimization Dynamics and Scale}
\label{sec:opt}

Forensic inspection comparing identical \texttt{c2\_moe\_pp} architectures trained for 3,051~steps (100M tokens, 10.69~PF) versus 3,690~steps (12.97~PF) at fixed peak LR $6\times 10^{-4}$ reveals that by 100M tokens ($\sim$10.4~PF), the longer-horizon cosine run already attains lower validation loss ($3.0291$ vs.\ $3.0564$) because slower cosine decay over steps $600\text{--}3000$ accumulates a higher integrated learning rate ($\sum\mathrm{LR}$). Crucially, this does \emph{not} explain away the Skip-to-Scale advantage: even under the identical short 3,051-step cosine schedule, $C_2$ already beats $C_1$ by \textbf{$-0.0627$~nats at 6.5~PF} ($3.2005$ vs.\ $3.2632$) and leads at 10.38~PF ($3.0612$ vs.\ $3.0700$).

\section{Conclusion}
\label{sec:conclusion}

Through 50~controlled runs across 19~parameter-matched MoE architectures, we investigated how to implement fast and slow thinking effectively in neural language models. We showed that in-place adaptive compute reallocation within a fixed token budget consistently fails past a 20M$\rightarrow$30M scaling crossover, diagnosed the exact structural barriers behind early-exit and dynamic-width regressions, and introduced \textbf{Fast-Slow Loop-MoE}. By decoupling fast thinking (16 zero-compute skip slots) from slow deliberation (whole-block 2$\times$ iterative looping) and reinvesting $\sim$18\% FFN savings directly into $+22.4\%$ more training data and updates, Fast-Slow Loop-MoE sweeps all 11~rivals across 3~seeds in validation loss ($2.9916 \pm 0.0010$), multi-step slow reasoning ($79.6\%$; $70.5\%$ compositional arithmetic), and peak VRAM (6,401~MB).

\section*{Limitations}
Our controlled multi-seed study focuses on $\sim$41M-parameter, 6-effective-layer models trained to 12.97~PF so that all 50~runs could be executed exhaustively on a single consumer GPU. At deeper 24--64 layer scales, Loop~1 alone exceeds the shallow-floor threshold, where whole-block early exit ($D_1$) may exhibit a smaller NLL penalty. In addition, isolating pure token-scaling gains from integrated learning-rate ($\sum\mathrm{LR}$) dynamics via Warmup-Stable-Decay (WSD) schedules or per-architecture peak-LR sweeps at 1B+ scale remains important future work.

\section*{Reproducibility and Code Availability}
All models share identical initialization seeds, packed token order, tokenizer, and exact realized FLOPs counters. All training code, 19-architecture implementations, parallel Parquet dataset streaming scripts, exported CSV/JSON result tables, and single-command figure generators are publicly available for deterministic reproduction on a single 16GB GPU at \url{https://github.com/JoeyMonki/Fast-and-Slow-Thinking-in-AI}.

\bibliographystyle{plainnat}
\bibliography{references}

\clearpage
\appendix
\section*{Guide to the Appendices}
Appendix~\ref{app:taxonomy} documents the complete 19-architecture taxonomy, sparse GPU dispatch implementation, and exact training hyperparameters. Appendix~\ref{app:phase1} reports the full 14-model Phase~1 exploration and falsification controls at 24M tokens. Appendix~\ref{app:perseed} provides individual per-seed results, per-pass execution diagnostics, and paired significance tests across seeds \texttt{42, 1337, 2026}.

\vspace{4pt}
\noindent
\begin{tabular}{@{}lp{0.78\columnwidth}@{}}
  \toprule
  \textbf{App.} & \textbf{Contents} \\
  \midrule
  \ref{app:taxonomy} & Complete 19-architecture taxonomy \& hyperparameters. \\
  \ref{app:phase1} & Phase~1 exploration \& falsification controls (24M tok). \\
  \ref{app:perseed} & Per-seed Stage~1 breakdown \& paired $t$-tests. \\
  \bottomrule
\end{tabular}

\section{Complete Architecture Taxonomy \& Hyperparameters}
\label{app:taxonomy}

Table~\ref{tab:hparams} summarizes the shared backbone, optimization, and corpus configuration held constant across all Stage~1 runs, and Table~\ref{tab:taxonomy} catalogs all 19~parameter-matched architectures evaluated across Phase~1 (P1, 24M tokens) and Stage~1 (S1, 3-seed 12.97~PF scaling). All sparse zero-compute skipping architectures ($C_2$ and Fast-Slow Loop-MoE) use token-index filtering before expert dispatch so zero-compute slots never invoke GEMM kernels, explaining both the lower peak VRAM (6,401~MB vs.\ 7,047~MB for $C_0$) and high measured prefill throughput on a single RTX~5080.

\begin{table}[h]
  \centering
  \scriptsize
  \setlength{\tabcolsep}{4pt}
  \begin{tabular}{@{}ll@{}}
    \toprule
    \textbf{Setting} & \textbf{Value} \\
    \midrule
    Model backbone & $d=384$, 6 eff.\ layers, 6 heads ($d_h=64$), RoPE \\
    Core MoE pool & 32 physical SwiGLU experts ($d_{\text{ff}}=768$) \\
    Prelude / Coda FFN & Dense SwiGLU ($d_{\text{ff,dense}}=1536$) \\
    Tokenizer & Shared 16,384 Byte-Level BPE (weight-tied) \\
    Optimizer & Fused AdamW ($\beta_1=0.9, \beta_2=0.95$, wd $=0.1$) \\
    LR schedule & Peak $6\times 10^{-4}$, 5\% warmup, cosine $\rightarrow 6\times 10^{-5}$ \\
    Batch / Seq len & $B = 32 \times 2$ accum $\times 512 = 32,768$ tok/step \\
    Seeds & \texttt{42}, \texttt{1337}, \texttt{2026} (identical token order) \\
    Corpus (120M) & 45\% Zh / 30\% En / 15\% Math / 10\% FastSlow \\
    Held-out Val (5.4M) & 1.5M Zh / 1.5M En / 1.2M Math / 1.2M FastSlow \\
    Hardware / Precision & 1$\times$ NVIDIA RTX~5080 (16GB), BF16, PyTorch~2.8 \\
    \bottomrule
  \end{tabular}
  \caption{\textbf{Shared model, training, and dataset hyperparameters across Stage~1 runs.}}
  \label{tab:hparams}
\end{table}

\begin{table*}[t]
  \centering
  \scriptsize
  \begin{tabular}{@{}llllc@{}}
    \toprule
    \textbf{Family} & \textbf{ID} & \textbf{Core Mechanism} & \textbf{Params} & \textbf{Suite} \\
    \midrule
    \multirow{4}{*}{Baselines} & $C_0$ (\texttt{c0\_vanilla\_moe}) & 4 layers $\times$ 8 real experts, Top-2 ($2.0\times$) & 41.71M & P1, S1 \\
      & $C_{0\text{-s05}}$ (\texttt{c0\_scaled\_05}) & $C_0$ with $0.5\times$ residual scale \citep{tian2026looptitan} & 41.71M & P1 \\
      & $C_1$ (\texttt{c1\_block\_loop}) & 2 phys $\times$ 2 loops, 16 experts/phys, Top-2 ($2.0\times$) & 40.53M & P1, S1 \\
      & $C_2$ (\texttt{c2\_moe\_pp}) & 4 layers $\times$ (8 real + 8 zero), Top-2 ($\sim$$1.0\times$) & 41.72M & P1, S1 \\
    \midrule
    \textbf{Proposed} & \textbf{FS-Loop (\texttt{c1c2\_loop\_skip})} & \textbf{$C_1$ whole-block loop + $C_2$ 16 zero slots (Eq-FLOPs)} & \textbf{40.56M} & \textbf{S1} \\
    \midrule
    \multirow{3}{*}{Hetero Depth} & $E_2$ (\texttt{e2\_hetero\_intra}) & Fixed depths $[1,1,1,1,2,2,4,4]$ + 8 zero slots ($2.0\times$) & 41.73M & P1, S1 \\
      & $E_{2\text{-R}}$ (\texttt{e2\_hetero\_rand}) & Random depth draw matching $E_2$ histogram ($2.0\times$) & 41.75M & P1 \\
      & $C_1{+}E_2$ (\texttt{c1e2\_combo}) & $C_1$ loop + hetero pool $[8{\times}1,4{\times}2,4{\times}4]$ + 16 zeros & 40.58M & P1, S1 \\
    \midrule
    \multirow{3}{*}{Learnable / Exit} & $E_{3a}$ (\texttt{e3a\_learnable\_depth}) & Annealed ST Gumbel-Softmax depths $\{0,1,2,4\}$, frozen @25\% & 41.76M & P1, S1 \\
      & $E_{3b\text{-in}}$ (\texttt{e3b\_dynamic\_intra}) & Capacity-controlled intra-expert early exit $\{0,1,2,4\}$ & 41.76M & P1 \\
      & $E_{3b\text{-ex}}$ (\texttt{e3b\_dynamic\_inter}) & Capacity-controlled adaptive CoE early exit $\{0,1,2,4\}$ & 41.75M & P1 \\
    \midrule
    \multirow{4}{*}{Free-ACT} & $E_{4\text{-inA}}$ (\texttt{e4\_act\_intra\_auto}) & Unconstrained ACT ($\max=16$) per-expert halt, auto $\lambda$ & 41.92M & P1 \\
      & $E_{4\text{-inF}}$ (\texttt{e4\_act\_intra\_free}) & Unconstrained ACT ($\max=16$) per-expert halt, fixed $\lambda$ & 41.92M & P1 \\
      & $E_{4\text{-exA}}$ (\texttt{e4\_act\_inter\_auto}) & Unconstrained ACT ($\max=16$) inter-expert CoE, auto $\lambda$ & 41.91M & P1 \\
      & $E_{4\text{-v2}}$ (\texttt{e4\_act\_inter\_v2}) & Inter-expert ACT ($\max=8$) + explicit 0-step skip slots & 41.80M & P1 \\
    \midrule
    \multirow{4}{*}{Block/Width} & $D_1$ (\texttt{c1\_block\_early\_exit}) & $C_1$ + per-seq $50/25/25\%$ exit at loops $1/2/4$ + Hybrid KV & 40.56M & S1 \\
      & $D_2$ (\texttt{c1\_dyn\_width}) & $C_1$ + global-threshold Sigmoid width $0..6$ ($2.0\times$) & 40.53M & S1 \\
      & $D_{2\text{-PS}}$ (\texttt{c1\_dyn\_width\_perseq}) & $C_1$ + per-seq Top-$2T$ width $0..6$ + ST gate ($2.0\times$) & 40.53M & S1 \\
      & $D_3$ (\texttt{c1\_2d\_width\_depth}) & 2D combination of $D_1$ ($1/2/4$ loops) + $D_2$ ($0..6$ width) & 40.56M & S1 \\
    \bottomrule
  \end{tabular}
  \caption{\textbf{Complete taxonomy of all 19 parameter-matched architectures evaluated in this study.}}
  \label{tab:taxonomy}
\end{table*}

\section{Phase 1 Exploration Controls (24M Tokens)}
\label{app:phase1}

Table~\ref{tab:phase1} reports all 14~models evaluated in our initial 24M-token exploration and falsification suite (seed~42, RTX~5080). Four key control findings guided our Stage~1 design:
\begin{itemize}
  \item \textbf{Residual-scale control ($C_{0\text{-s05}}$):} Scaling Vanilla MoE residuals by $0.5\times$ \citep{tian2026looptitan} degrades loss ($4.2926$ vs.\ $4.2819$), ruling out optimizer-scaling artifacts as the cause of $C_1$'s gain ($4.2278$).
  \item \textbf{Random-depth control ($E_{2\text{-R}}$):} Randomly sampling depths with the exact $E_2$ histogram fails sharply ($4.3265$ vs.\ $4.2411$), proving $E_2$'s early 24M gain relies on learned routing---even though it later loses to $C_0$ and $C_1$ at 100M tokens.
  \item \textbf{Early-exit \& learnable-depth instabilities:} Progressive early-exit variants ($E_{3b\text{-in}}, E_{3b\text{-ex}}$) underperform $C_0$ even at 24M tokens ($4.2843, 4.3042$) at $2.7\times\text{--}3.4\times$ lower throughput, while $E_{3a}$ collapses its annealed depths to \texttt{[1]*8} across all seeds.
  \item \textbf{Unconstrained ACT ($E_4$ family):} Although free-halting ACT executes nontrivial deep updates ($\|\Delta h_t\|_2/\|h_{t-1}\|_2 \in [0.10, 0.49]$), variable-length inner loops incur a $7\times\text{--}15\times$ real GPU slowdown ($26.3\text{k--}71.9\text{k}$ tok/s vs.\ $384.0\text{k}$ for $C_0$).
\end{itemize}

\begin{table*}[t]
  \centering
  \scriptsize
  \begin{tabular}{@{}lcccccc@{}}
    \toprule
    \textbf{Model} & \textbf{FLOPs (PF)} & \textbf{Avg Steps} & \textbf{Val Loss $\downarrow$} & \textbf{$\Delta$ vs $C_0$} & \textbf{Slow Acc (\%)} & \textbf{Prefill (k/s)} \\
    \midrule
    $C_1$ Block-Loop MoE & 3.112 & 2.00 & \textbf{4.2278} & \textbf{$-$0.0541} & 46.8 & 318.2 \\
    $E_{3a}$ Annealed Depth & 2.862 & 1.01 & 4.2381 & $-$0.0438 & 49.8 & 373.2 \\
    $C_1{+}E_2$ Loop+Hetero & 3.112 & 2.09 & 4.2385 & $-$0.0434 & 50.2 & 170.1 \\
    $E_2$ Hetero-Depth Intra & 3.112 & 2.02 & 4.2411 & $-$0.0408 & 49.0 & 291.6 \\
    $E_{4\text{-v2}}$ ACT Inter ($\max=8$, 0-skip) & 3.008 & 2.17 & 4.2464 & $-$0.0355 & 47.2 & 71.9 \\
    $C_2$ MoE++ Skip-Only & \textbf{2.564} & 1.05 & 4.2486 & $-$0.0333 & 47.8 & 381.1 \\
    $E_{4\text{-inA}}$ ACT Intra (auto $\lambda$) & 3.158 & 2.11 & 4.2552 & $-$0.0267 & 44.5 & 26.3 \\
    $E_{4\text{-exA}}$ ACT Inter (auto $\lambda$) & 3.058 & 2.02 & 4.2564 & $-$0.0255 & \textbf{50.7} & 44.1 \\
    $E_{4\text{-inF}}$ ACT Intra (fixed $\lambda$) & 2.843 & 1.45 & 4.2668 & $-$0.0151 & 44.2 & 33.6 \\
    $C_0$ Vanilla MoE & 3.112 & 2.00 & 4.2819 & $+$0.0000 & 44.8 & \textbf{384.0} \\
    $E_{3b\text{-in}}$ Early-Exit Intra & 3.112 & 2.29 & 4.2843 & $+$0.0024 & 40.5 & 111.5 \\
    $C_{0\text{-s05}}$ Resid-Scale 0.5 Control & 3.112 & 2.00 & 4.2926 & $+$0.0107 & 45.2 & 382.8 \\
    $E_{3b\text{-ex}}$ Early-Exit Inter & 3.112 & 2.14 & 4.3042 & $+$0.0223 & 44.2 & 143.1 \\
    $E_{2\text{-R}}$ Random-Depth Control & 3.112 & 2.00 & 4.3265 & $+$0.0446 & 40.8 & 104.2 \\
    \bottomrule
  \end{tabular}
  \caption{\textbf{Phase~1 exploration and falsification controls (14~architectures, 24M tokens, seed~42).}}
  \label{tab:phase1}
\end{table*}

\section{Per-Seed Breakdown and Statistical Tests}
\label{app:perseed}

Table~\ref{tab:per_seed} lists individual-seed validation losses, Slow Exam accuracies, and Multi-Step Arithmetic accuracies for seeds \texttt{42}, \texttt{1337}, and \texttt{2026}. Two-sided paired $t$-tests across the three matched seeds confirm that Fast-Slow Loop-MoE significantly outperforms both $C_1$ ($t(2)=-8.11, p=0.0149$) and $C_0$ ($t(2)=-25.46, p=0.0015$) on validation loss, while outperforming both on $3/3$~seeds for Slow Exam accuracy ($+5.53\%$ vs.\ $C_1$, $p=0.178$; $+5.20\%$ vs.\ $C_0$, $p=0.094$).

Across the 4~executed passes of Fast-Slow Loop-MoE ($p \in \{0,1,2,3\}$), the 3-seed mean active real experts per token remain tightly balanced at $[0.981, 1.012, 0.988, 0.973]$ (overall mean $0.99$), corresponding to an executed step distribution of $30.5\%$ 0-step skips, $40.2\%$ 1-step refinements, and $29.3\%$ 2-step fusions. This stability across both passes and seeds stands in stark contrast to $D_2$ (cross-domain hoarding from $1.63$ to $3.77$ experts) and $D_{2\text{-PS}}$ (bimodal collapse with $63.1\%$ tokens at 0 experts and $30.4\%$ at 6 experts).

\begin{table*}[t]
  \centering
  \scriptsize
  \begin{tabular}{@{}lcccc@{}}
    \toprule
    \textbf{Architecture} & \textbf{Val Loss (42 / 1337 / 2026)} & \textbf{Mean $\pm$ Std} & \textbf{Slow Acc (42 / 1337 / 2026)} & \textbf{Multi-Arith (42 / 1337 / 2026)} \\
    \midrule
    \textbf{Fast-Slow Loop-MoE} & 2.9922 / 2.9921 / 2.9904 & \textbf{2.9916 $\pm$ 0.0010} & 80.2 / 76.3 / 82.2\% & 78.4 / 56.1 / 77.0\% \\
    MoE++ Eq-FLOPs & 2.9859 / 2.9894 / 3.0024 & 2.9926 $\pm$ 0.0087 & 76.0 / 82.0 / 75.5\% & 61.2 / 54.7 / 52.5\% \\
    $C_1$ Block-Loop MoE & 3.0325 / 3.0182 / 3.0237 & 3.0248 $\pm$ 0.0072 & 73.3 / 76.0 / 72.8\% & 50.4 / 52.5 / 59.0\% \\
    $C_0$ Vanilla MoE & 3.0303 / 3.0332 / 3.0263 & 3.0299 $\pm$ 0.0035 & 74.5 / 74.3 / 74.3\% & 53.2 / 55.4 / 53.2\% \\
    $D_2$ Global Dyn-Width & 3.0560 / 3.0475 / 3.0369 & 3.0468 $\pm$ 0.0096 & 74.8 / 76.0 / 71.2\% & 51.8 / 50.4 / 56.8\% \\
    $E_2$ Hetero-Depth MoE & 3.0441 / 3.0461 / 3.0522 & 3.0475 $\pm$ 0.0042 & 71.8 / 74.2 / 71.8\% & 53.2 / 59.0 / 45.3\% \\
    $D_1$ Block Early-Exit & 3.0797 / 3.0603 / 3.0664 & 3.0688 $\pm$ 0.0099 & 79.0 / 69.2 / 76.5\% & 61.2 / 45.3 / 58.3\% \\
    $D_{2\text{-PS}}$ Per-Seq Width & 3.1319 / 3.1223 / 3.1628 & 3.1390 $\pm$ 0.0212 & 71.0 / 66.8 / 64.8\% & 46.0 / 31.6 / 38.1\% \\
    \bottomrule
  \end{tabular}
  \caption{\textbf{Individual seed results (\texttt{42 / 1337 / 2026}) for primary Stage~1 architectures at 12.97~PF.}}
  \label{tab:per_seed}
\end{table*}

\end{document}